\documentclass[10pt,twocolumn,letterpaper]{article}

\usepackage[letterpaper,top=0.9in,bottom=0.9in,left=0.75in,right=0.75in,columnsep=0.25in]{geometry}
\usepackage[T1]{fontenc}
\usepackage{times}
\usepackage{xspace}
\usepackage[dvipsnames]{xcolor}
\usepackage{graphicx}
\usepackage{amsmath}
\usepackage{amssymb}
\usepackage{booktabs}
\usepackage[numbers,sort&compress]{natbib}
\usepackage{etoolbox}
\usepackage[font=small,labelfont=bf]{caption}
\usepackage[font=footnotesize,subrefformat=parens]{subcaption}
\usepackage[hyphens]{url}
\usepackage[shortlabels,inline]{enumitem}

\usepackage{cuted}

\usepackage{currfile}

\usepackage{caption}
\usepackage[normalem]{ulem}

\usepackage{placeins}   %

\definecolor{linkblue}{rgb}{0.21,0.49,0.74}
\usepackage[breaklinks,colorlinks,allcolors=linkblue]{hyperref}
\usepackage[capitalize]{cleveref}
\usepackage{colortbl}
\definecolor{sigreen}{HTML}{009E73}   %
\colorlet{oursrow}{sigreen!8}         %

\newcommand{\add}[1]{{\color{red}\vrule width 0.5pt}\bgroup\markoverwith{\textcolor{red}{\rule[-0.7ex]{2pt}{0.5pt}}\llap{\textcolor{red}{\rule[2.1ex]{2pt}{0.5pt}}}}\ULon{#1}{\color{red}\vrule width 0.5pt}}

\makeatletter
\DeclareRobustCommand\onedot{\futurelet\@let@token\@onedot}
\def\@onedot{\ifx\@let@token.\else.\null\fi\xspace}

\makeatother

\title{SignEcho: Asymmetric Unification and Self-Verification for \\ Isolated Sign Language Recognition and Generation}

\author{%
\setlength{\tabcolsep}{0pt}%
\begin{tabular}{c}
  \begin{tabular}{c}
    Chang Liu\textsuperscript{1}\\[1mm]
    {\footnotesize\tt chang.liu-2@unitn.it}
  \end{tabular}
  \hspace{7mm}
  \begin{tabular}{c}
    Niccol\`{o} Biondi\textsuperscript{1}\\[1mm]
    {\footnotesize\tt niccolo.biondi@unitn.it}
  \end{tabular}
  \hspace{7mm}
  \begin{tabular}{c}
    Ke Han\textsuperscript{1,*}\\[1mm]
    {\footnotesize\tt ke.han.aca@gmail.com}
  \end{tabular}
  \hspace{7mm}
  \begin{tabular}{c}
    Gloria Isotton\textsuperscript{1}\\[1mm]
    {\footnotesize\tt gloria.isotton@unitn.it}
  \end{tabular}
  \\[5mm]
  \begin{tabular}{c}
    Teng Long\textsuperscript{1}\\[1mm]
    {\footnotesize\tt teng.long@unitn.it}
  \end{tabular}
  \hspace{7mm}
  \begin{tabular}{c}
    Feng Xue\textsuperscript{1}\\[1mm]
    {\footnotesize\tt feng.xue@unitn.it}
  \end{tabular}
  \hspace{7mm}
  \begin{tabular}{c}
    Davide Talon\textsuperscript{2}\\[1mm]
    {\footnotesize\tt dtalon@fbk.eu}
  \end{tabular}
  \hspace{7mm}
  \begin{tabular}{c}
    Elisa Ricci\textsuperscript{1,2}\\[1mm]
    {\footnotesize\tt e.ricci@unitn.it}
  \end{tabular}
  \\[4mm]
  \textsuperscript{1}University of Trento, Italy
  \quad
  \textsuperscript{2}Fondazione Bruno Kessler, Italy
\end{tabular}%
}

\date{}
\begin{document}
\twocolumn[{%
  \renewcommand\twocolumn[1][]{#1}%
  \maketitle
  \begin{center}
\centering
\vspace{-1.5em}
\includegraphics[width=\linewidth]{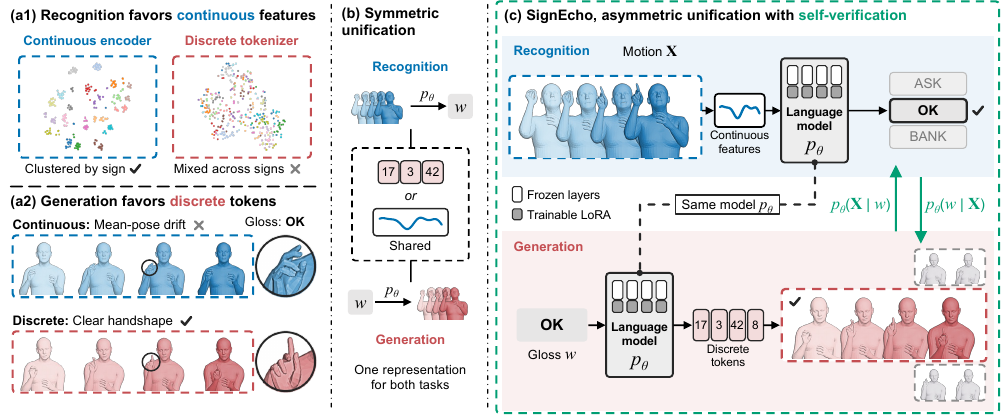}
\captionsetup{hypcap=false}
\captionof{figure}{\textbf{Continuous for recognition, discrete for generation.}
Recognition and generation favor different motion representations. (a1) Features of a continuous encoder cluster by sign, whereas codes of a discrete tokenizer mix across signs. (a2) Continuous generation drifts toward the mean pose, whereas discrete tokens keep a clear handshape. (b) Existing unified sign language models share one representation for both tasks. 
(c) SignEcho uses continuous motion features for recognition and discrete motion tokens for generation within one language model, and verifies its own candidates without additional models or training.
}
\captionsetup{hypcap=true}
\label{fig:teaser}%
\end{center}

}]
{\let\thefootnote\relax\footnotetext{\textsuperscript{*}Corresponding author.}}
\begin{abstract}
Recent efforts to unify sign language recognition and generation typically adopt a shared motion representation, either discrete tokens or continuous features. However, the two tasks have different modeling requirements, as recognition benefits from continuous features that keep the fine hand details separating similar signs, whereas generation favors discrete tokens that select one of the many valid motions of a gloss. Moreover, existing unified models largely focus on joint training, leaving their complementary capabilities underutilized at inference time. We introduce SignEcho, an asymmetric unified framework that addresses both limitations within a single language model. SignEcho uses continuous motion features for recognition and discrete motion tokens for generation. Because both directions share one model, SignEcho can perform training-free self-verification, where the model checks its own candidates in both directions, rescoring candidate glosses by how well they agree with the observed motion and selecting among candidate generated motions by how well they are recognized as the target sign. On the isolated sign benchmarks NationalCSL-DP and ASL Citizen, SignEcho achieves state-of-the-art performance in both tasks, with recognition accuracies of 94.61\% and 82.16\% and back-translation accuracies of 96.24\% and 75.61\% for its generated signs. Self-verification accounts for 2.4 and 14.1 points of these back-translation accuracies, without additional models or training. Project page: \href{https://signecho.pages.dev/}{signecho.pages.dev}.
\end{abstract}

\section{Introduction}
\label{sec:intro}

Effective sign language communication requires both recognition and generation. For isolated signs, the two are inverse to each other, as recognition maps a signing motion to its gloss, the written label of the sign, and generation maps a gloss to a signing motion. Despite this inverse relation, they have traditionally been studied independently, with substantial progress in recognition~\citep{i3d,wlasl,mska,nlaslr,unisign,sign2gpt} and generation~\citep{progtrans,neuralsignactors,signidd,soke,signavatars}. Recent unified models instead handle sentence-level translation and generation with a single network~\citep{liu2026bridging, li2026signgpt, an2026signflip}, typically by converting motion into one representation shared by both directions, either \emph{discrete tokens}~\citep{liu2026bridging,li2026signgpt} or \emph{continuous features}~\citep{an2026signflip}.

However, the two tasks favor different motion representations, as illustrated in \cref{fig:teaser}a. When studied independently, strong recognizers operate on continuous features~\citep{nlaslr,unisign,vsnet,videomaev2,shubert}, whereas motion generators increasingly predict discrete tokens~\citep{t2mgpt,motiongpt,momask,soke}.
Recognition has to distinguish signs that differ only in subtle details, such as the shape of a hand, the orientation of the palm, or the direction of a movement. Continuous features preserve these details, whereas quantizing motion into a limited set of discrete codes discards part of them.
Generation has to produce one specific motion from a gloss, which names the sign but leaves its speed, amplitude, and style open. Continuous sign generation has been observed to drift toward the mean pose, producing under-articulated hands~\citep{saunders2021continuous,an2026signflip}, whereas discrete tokens turn generation into classification over a learned codebook and so select one valid motion instead of averaging them~\citep{soke}.
A unified model with one shared representation must therefore compromise one of the two tasks, which motivates a motion interface per task.

Even with suitable representations, it is unclear what unification gains, since joint training alone does not necessarily outperform separately trained models~\citep{janus,unig2u}, and existing unified sign models share parameters across both directions~\citep{liu2026bridging,li2026signgpt,an2026signflip} but use each direction independently at inference. Since both directions model the same gloss--motion relationship from opposite ends, one model can check its own predictions, as a generated motion should be recognizable as its gloss and a predicted gloss should explain the observed motion. Like an echo, a correct prediction should be mapped back to its input by the inverse direction. Recent unified multimodal models have begun to use understanding to verify generated outputs~\citep{unigen,unit}, but verification in both directions within one multimodal model remains largely unexplored. This motivates self-verification, where one model checks its own candidates in both tasks, and its recognition direction in particular selects among realizations of a generated sign, turning unification from parameter sharing into a way for one model to improve its own predictions.

We introduce SignEcho, an \emph{asymmetric unified framework} that gives recognition and generation the different motion representations they need. SignEcho uses a single language model that reads continuous motion features for recognition and predicts discrete motion tokens for generation. For recognition, a motion encoder extracts continuous features for gloss prediction. It is initialized by masked motion modeling~\citep{mae,mamp}, which compensates for the few labeled examples per sign. For generation, the model predicts residual-quantized motion tokens~\citep{momask} through parallel masked decoding. Janus~\citep{janus} separates the two representations for images, but for the opposite reason, as there generation rather than understanding needs the fine detail. Both directions depend on the hand details that distinguish signs, so we make them explicit on two sides. On the motion side, we propose SiMPL-X, a sign-oriented articulatory re-parameterization of SMPL-X~\citep{smplx} that states handshape, palm orientation, and hand position directly instead of leaving them implicit in a chain of joint rotations. On the language side, the model learns to reconstruct the dictionary description of each gloss, which lists these details, from its hidden state.

At inference, SignEcho performs self-verification, in which the model checks its own candidates without additional models or training. For generation, stochastic masked decoding proposes multiple candidate motions, which the recognition direction verifies by how well each is recognized as the target sign. In addition, the model rescores candidate glosses in recognition by how well each explains the observed motion, including the likelihood of its motion tokens under the generation direction and of its dictionary description. The two parts reinforce each other, as the asymmetric design keeps recognition strong and recognition in turn verifies generation (\cref{sec:exp_asym,sec:exp_verify}).

We summarize our main contributions below.
\begin{itemize}
    \item We propose \textbf{SignEcho}, an asymmetric unified framework that gives each direction the representation it needs, continuous features for recognition and discrete tokens for generation, within a single language model, and grounds both directions in the articulatory details that distinguish signs (SiMPL-X and dictionary descriptions).
    \item We introduce \textbf{training-free self-verification}, where one model checks its own candidates in both tasks without additional models.
    \item SignEcho achieves state-of-the-art recognition and generation on NationalCSL-DP~\cite{nationalcsl} and ASL Citizen~\cite{desai2023asl}, and self-verification improves the back-translation accuracy of its generated signs by up to 14.1 points.
\end{itemize}

\section{Related Work}
\label{sec:related}

\noindent\textbf{Sign language recognition and generation.}
Isolated sign language recognition (SLR) aims to identify individual signs from visual observations, predicting for each its gloss, a written label that transcribes the sign.
Early approaches primarily relied on RGB-based spatiotemporal modeling~\citep{i3d,wlasl}, while subsequent works adopted skeleton-based representations~\citep{stgcn,mska,vsnet,nlaslr} to capture articulated motion.
Large-scale visual pretraining~\citep{videomaev2,shubert}, multimodal representation learning~\citep{signclip,unisign,zhou2025scaling}, and pretrained language models~\mbox{\citep{sign2gpt,signllm_translate}} have further improved recognition.

In the reverse direction, sign language generation (SLG) synthesizes signing motions from linguistic inputs.
Existing approaches range from autoregressive motion prediction~\citep{progtrans} to diffusion-based generation~\citep{neuralsignactors,signidd} and discrete motion modeling~\citep{soke}.
Related advances in general human motion generation have demonstrated the effectiveness of vector-quantized motion tokens~\citep{t2mgpt,motiongpt,momask} and masked iterative decoding~\citep{maskgit,momask}.

Phonological descriptions of signs, such as handshape, location, and movement, have been used to supervise recognition~\citep{kezar_phonology,min2026lexsign} and to condition generation~\citep{maximo2026generating,hong2026toward}. SignEcho instead reconstructs dictionary descriptions from its hidden state and uses them to verify both directions.

\noindent\textbf{Motion representations.}
Sign language recognition commonly operates on RGB videos~\citep{i3d,wlasl,videomaev2} or body and hand keypoints~\citep{stgcn,mska,nlaslr}.
Sign generation, in contrast, increasingly adopts parametric body models~\citep{neuralsignactors,soke,signavatars}, most notably SMPL-X~\citep{smplx}, which jointly models the body, hands, and face and can be rendered directly or drive animatable avatars~\citep{moreau2024hugs,moon2024exavatar,qiu2025anigs,zhang2025guava}.
Yet SMPL-X is rarely used for recognition.
Its pose is parameterized by joint rotations relative to their parents, so the hand details that distinguish signs are only implicit in the chain of rotations.
SiMPL-X makes these articulations explicit for both directions while remaining convertible to SMPL-X.

\noindent\textbf{Unified sign understanding and generation.}
Uni-SLTP~\citep{liu2026bridging} uses a shared motion tokenizer to connect semantic understanding with motion reconstruction, while SignGPT~\citep{li2026signgpt} jointly models sign understanding and generation through a shared language model with task-specific output structures.
SignFLIP~\citep{an2026signflip} instead aligns the two directions stage-wise in a continuous latent space.
All three address sentence-level translation and generation, and each uses a single motion representation for both directions.

Beyond sign language, unified models place multiple modalities in a shared token sequence~\citep{chameleon,motiongpt} or combine autoregressive prediction with generative modeling~\citep{transfusion,showo}.
Sharing one model between the two tasks can lower performance in one of them~\citep{janus}.
LMFusion~\citep{lmfusion} therefore freezes the text modules of the language model, and Janus~\citep{janus} decouples visual encoding for understanding and generation, attributing the conflict to the different granularity of visual information the two tasks require.
In images, understanding relies on coarse semantics and generation on fine detail. For signs, it is recognition that depends on fine articulatory detail (\cref{sec:intro}).
SignEcho therefore gives each direction its own motion interface, continuous features for recognition and discrete tokens for generation, which to our knowledge no previous unified sign language model does.
The two encoders of Janus are pretrained separately on external data and never interact, whereas both interfaces of SignEcho are learned from the same SiMPL-X motion.

\noindent\textbf{Inference-time verification.}
Contrastive vision-language models rerank generated images~\citep{dalle}.
In machine translation, noisy-channel approaches use reverse translation probabilities to rescore translation hypotheses~\citep{noisychannel}.
Dual inference~\citep{xia2017dualinference} rescores the predictions of a model with the likelihood of its reverse model, and model-level dual learning~\citep{xia2018modeldual} shares parameters between the two directions.
Learned verifiers have also been developed to select candidate solutions in mathematical reasoning~\citep{verifiers,testtime}, and language models can verify their own answers by predicting masked conditions of the question back from them~\citep{weng2023selfverification}.
UniGen~\citep{unigen} uses understanding-based verification to select generated images, while UniT~\citep{unit} performs iterative reasoning, verification, and refinement within a unified multimodal framework.
However, they verify mainly generated outputs.
SignEcho verifies both its recognition and its generation outputs within a single model whose two directions use different motion representations, rescoring candidate glosses by how well they explain the observed motion, similar to noisy-channel reranking~\citep{noisychannel}, and selecting candidate motions by how well each is recognized as the target sign, without additional models or training.

\section{Method}
\label{sec:method}
\label{sec:formulation}

\begin{figure*}[t]
  \centering
  \includegraphics[width=\linewidth]{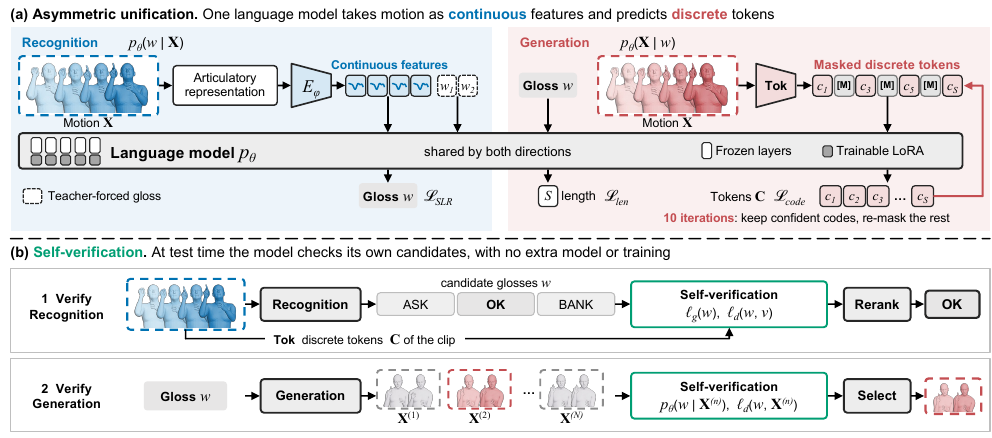}
  \caption{\textbf{Overview of SignEcho.}
  (a) One language model $p_\theta$, with a LoRA shared by both directions.
  For recognition, a self-supervised encoder maps the motion $\mathbf{X}$ to continuous features $E_\varphi(\mathbf{X})$, from which the gloss $w$ is predicted (\cref{eq:slr}).
  For generation, an RVQ tokenizer provides the tokens $\mathbf{C}=\mathrm{Tok}(\mathbf{X})$, and the model predicts the codes of masked tokens (\cref{eq:code}) and the length $S$.
  (b) At test time, $p_\theta$ verifies its own candidates.
  Recognition candidates are reranked by the generative check $\ell_g$ and the description check $\ell_d$ (\cref{eq:rerank}), and the candidate motion with the highest gloss and description likelihood is kept (\cref{eq:bon}).}
  \label{fig:overview}
\end{figure*}

SignEcho recognizes and generates isolated signs with a single  language model $p_\theta$~\cite{qwen3}, adapted with LoRA~\cite{lora} shared by both directions, where $\theta$ denotes its trainable parameters (\cref{fig:overview}).
Given the 3D motion $\mathbf{X} = (\mathbf{x}_1,\dots,\mathbf{x}_T)$ of a sign over $T$ frames and its gloss $w \in \mathcal{W}$, written as text tokens $(w_1,\dots,w_L)$, sign language recognition models $p(w \mid \mathbf{X})$ and sign language generation models $p(\mathbf{X} \mid w)$.
The two directions share the language model but represent motion differently.
Recognition must distinguish signs that differ in subtle articulatory details, so it takes continuous motion features as input.
Generation must choose one of the many motions that fit a gloss, so it predicts discrete motion tokens.
Both interfaces are built on SiMPL-X, a common articulatory representation of the signing body (\cref{sec:repr}).
We describe the recognition direction (\cref{sec:slr}), the generation direction (\cref{sec:slg}), and their joint training with description reconstruction (\cref{sec:model}), and finally show how the model verifies its own candidates at inference (\cref{sec:verify}).

\subsection{SiMPL-X motion representation}
\label{sec:repr}

Signs are distinguished by handshape, palm orientation, location, and movement~\cite{stokoe,sandler2012phonological}.
Both interfaces start from SMPL-X~\cite{smplx}, fitted to each video from body keypoints~\cite{sapiens2}, hand poses~\cite{wilor}, facial parameters~\cite{teaser}, and body poses~\cite{gvhmr}.
SMPL-X stores the rotation of each joint relative to its kinematic parent,
so handshape, palm orientation, and location are not given by any single parameter but must be composed along the kinematic chain.
For example, the palm orientation relative to the torso is the product of the rotations of the collar, shoulder, elbow, and wrist.
We therefore propose SiMPL-X, a $268$-dimensional articulatory representation $\mathbf{x}_t$ per frame that states such properties directly.
It provides the palm orientation as a single rotation, the handshape relative to the wrist, and the position and velocity of each hand.
It can be converted to and from SMPL-X exactly, as detailed in the appendix.

\subsection{Recognition}
\label{sec:slr}

Recognition feeds the motion $\mathbf{X}$ into the language model, which then predicts its gloss $w$.
The motion enters the language model as continuous features $E_\varphi(\mathbf{X})$, produced by a motion encoder $f$ and an MLP projector into the embedding space of the language model, together denoted $E_\varphi$.

\noindent\textbf{Motion encoder.}
The encoder takes the SiMPL-X representation of \cref{sec:repr} and splits each frame $\mathbf{x}_t$ into five parts $\mathcal{P}$, namely the two hands, the body, the face, and the hand path.
Each part is embedded by its own MLP, the part embeddings are fused by a linear layer $\mathbf{W}_f$, and after downsampling time by four with strided convolutions $\mathrm{Down}_4$, a bidirectional Transformer models the temporal context,
\begin{equation}
  \begin{aligned}
    \mathbf{e}_t &= \mathbf{W}_f\big[\mathrm{MLP}_p(\mathbf{x}^{p}_t)\big]_{p\in\mathcal{P}}, \\
    f(\mathbf{X}) &= \mathrm{Transformer}\big(\mathrm{Down}_4(\mathbf{e}_1,\dots,\mathbf{e}_T)\big),
  \end{aligned}
  \label{eq:enc}
\end{equation}
where $[\cdot]$ denotes concatenation along the feature dimension.
The resulting $T/4$ features are projected and passed to the language model without quantization.
Isolated sign datasets provide few labeled examples per sign, and masked pretraining on hand and body poses helps recognition when labels are scarce~\cite{signbert,signbertplus,best}.
We therefore initialize $f$ by masked motion modeling~\cite{mae,simmim,mamp} on the training split.
About $70\%$ of the frames are masked in contiguous spans, and a lightweight head $g$ on the encoder output $f(\tilde{\mathbf{X}})$ of the masked motion $\tilde{\mathbf{X}}$ predicts the masked frames $\hat{\mathbf{x}}_t$ and their frame differences $\hat{\mathbf{u}}_t$ at the masked frames $\Omega$,
\begin{equation}
  \mathcal{L}_\text{mm} = \frac{1}{|\Omega|}\sum_{t\in\Omega} \|\hat{\mathbf{x}}_t-\mathbf{x}_t\|_2^2 + \frac{1}{|\Omega'|}\sum_{t\in\Omega'} \|\hat{\mathbf{u}}_t-\mathbf{u}_t\|_2^2,
  \label{eq:mm}
\end{equation}
where $\mathbf{u}_t = (\mathbf{x}_t-\mathbf{x}_{t-1})/\boldsymbol{\sigma}_\Delta$ is normalized by the per-dimension standard deviation of frame differences on the training set, and $\Omega'$ excludes the first frame of each clip.
The head $g$ is then discarded.

\noindent\textbf{Recognition objective.}
Given the features $E_\varphi(\mathbf{X})$, the language model predicts the gloss autoregressively,
\begin{equation}
  \mathcal{L}_\text{SLR} = -\sum_{i=1}^{L} \log p_\theta\big(w_i \mid w_{<i},\, E_\varphi(\mathbf{X})\big),
  \label{eq:slr}
\end{equation}
which trains the language model together with $E_\varphi$.
Because the gloss is produced as text by the language-model head rather than by a classifier over $\mathcal{W}$, the likelihood $p_\theta(w \mid \mathbf{X})$ of any candidate gloss can be computed by teacher forcing~\cite{williams1989learning}.

\subsection{Generation}
\label{sec:slg}

\noindent\textbf{Motion tokenizer.}
\label{sec:tok}
A tokenizer maps motion to discrete tokens $\mathbf{C}=\mathrm{Tok}(\mathbf{X})$, and its decoder maps tokens back to motion $\hat{\mathbf{X}}=\mathrm{Dec}(\mathbf{C})$.
It has three branches, one for the body including the face and one for each hand.
The tokenizer encodes every four frames into one motion token, so a clip of $T$ frames gives $S=T/4$ motion tokens, and each branch quantizes its part of a motion token by residual vector quantization~\cite{momask} with three levels.
The $s$-th motion token is thus represented by $3\times3$ codes $c_{s,b,l}$, where $b$ indexes the branch and $l$ the level.
The codebooks are updated by exponential moving averages with dead-code reset~\cite{momask}, and the tokenizer is trained with the reconstruction, velocity, and commitment losses of~\cite{t2mgpt} and then frozen.

\noindent\textbf{Masked token prediction.}
A generation sequence consists of the gloss, a motion-output token $\langle\texttt{MOT}\rangle$, and the $S$ motion tokens of the clip.
The language model attends causally, so each input sees only the inputs before it, which suits text produced one token at a time.
For motion, however, it would force the tokens to be generated one by one from left to right, although each depends on the movement of the whole sign, before and after it.
We therefore let the motion tokens attend to each other bidirectionally by changing only the attention mask, while the gloss and all recognition sequences stay causal, so the same weights decode text token by token and motion in parallel.
During training, a subset $M$ of motion tokens is masked, with the masking ratio drawn from a cosine schedule, and a code head predicts their codes,
\begin{equation}
  \mathcal{L}_\text{code} = -\frac{1}{3\times 3\,|M|}\sum_{s\in M}\sum_{b,l} \log p_\theta\big(c_{s,b,l} \mid \mathbf{C}_{\setminus M},\, w\big).
  \label{eq:code}
\end{equation}
Since the number of motion tokens must be fixed before decoding, a length head on $\langle\texttt{MOT}\rangle$ predicts $S$ with a cross-entropy loss $\mathcal{L}_\text{len} = -\log p_\theta(S \mid w)$.
The gloss is dropped with a small probability to enable classifier-free guidance~\cite{cfg}.
At inference, the length head predicts $S$, and the motion tokens start fully masked and are filled by masked iterative decoding~\cite{maskgit} with classifier-free guidance.

\subsection{Joint training}
\label{sec:model}
\label{sec:unified}

Recognition and generation sequences are mixed in equal proportion, each beginning with a control token that selects the direction, and a separate model is trained for each dataset.
Each gloss is also paired with a dictionary description of its handshape, orientation, location, and movement.
To make the hidden state $\mathbf{z}$ after the middle layers of the language model $p_\theta$ informative about articulation, this state is projected to a single input embedding, from which the same language model decodes the description, with a loss $\mathcal{L}_\text{desc}$ detailed in the appendix.
As the description can only be decoded from this one state, the state must encode how the sign is articulated, and it later serves as a check (\cref{sec:verify}).
The model is trained with
\begin{equation}
  \mathcal{L} = \mathcal{L}_\text{SLR} + \mathcal{L}_\text{code} + \lambda_\text{len}\,\mathcal{L}_\text{len} + \lambda_\text{desc}\,\mathcal{L}_\text{desc},
  \label{eq:total}
\end{equation}
where $f$ is pretrained and the tokenizer stays frozen.

\subsection{Inference with self-verification}
\label{sec:verify}

Recognition and generation model the same gloss--motion relation from opposite ends, so the model can check its own predictions.
A correct gloss should explain the observed motion, and a correct motion should be recognized as its gloss.
Since both directions share one model, these checks need no additional model or training.
We refer to them together as self-verification.

\noindent\textbf{Recognition.}
Beam search on each view $\mathbf{X}^{(v)}$, $v \in \mathcal{V}$, of a clip, such as the original motion, its mirrored copy, and a temporally resampled copy, yields candidate glosses $w$ with log-probabilities $r_v(w)=\log p_\theta(w \mid \mathbf{X}^{(v)})$, which are pooled across views.
The \textit{generative check} asks whether a candidate explains the observed motion.
The clip is tokenized into $\mathbf{C}$, $K$ subsets of tokens $M_k$ are masked, and the generation direction scores the true codes by their summed log-probability,
\begin{equation}
\ell_g(w) = \frac{1}{K} \sum_{k=1}^{K} \log p_\theta\big(\mathbf{C}_{M_k} \mid \mathbf{C}_{\setminus M_k}, w\big).
\label{eq:gen_check}
\end{equation}
The \textit{description check} asks whether a motion carries the articulation that the dictionary gives for the candidate. With $\mathbf{z}_v$ the hidden state $\mathbf{z}$ computed when the model reads motion $v$, the reconstruction of \cref{sec:model} scores the description $d_w$ of the candidate,
\begin{equation}
  \ell_d(w, v) = \log p_\theta\big(d_w \mid \mathbf{z}_v\big).
  \label{eq:desc_main}
\end{equation}

The candidates are ranked by
\begin{equation}
\begin{aligned}
r(w) = {}& \sum_{v \in \mathcal{V}} r_v(w) + \gamma \sum_{v \in \mathcal{V}_d} \ell_d(w, v) \\
&+ \alpha\, \ell_g(w) + \beta \log p_\theta(S \mid w),
\end{aligned}
\label{eq:rerank}
\end{equation}
where $\mathcal{V}_d$ are the views used by the description check, the last term is the likelihood of the clip length under the length head of \cref{sec:slg}, and the view sets, the normalization of $\ell_d$, and the weights $\gamma, \alpha, \beta$ are selected on the validation set.
A candidate missing from a view or a check receives the lowest score of that view or check minus one.

\noindent\textbf{Generation.}
For a target gloss $w$, stochastic decoding samples $N$ candidate token sequences $\mathbf{C}^{(n)}$, decoded into motions $\mathbf{X}^{(n)}=\mathrm{Dec}(\mathbf{C}^{(n)})$.
The recognition direction encodes each candidate with $E_\varphi$ and scores the gloss and its description, and the candidate with the highest combined score is selected,
\begin{equation}
  n^* = \arg\max_{n} \Big[\log p_\theta\big(w \mid \mathbf{X}^{(n)}\big) + \ell_d(w, \mathbf{X}^{(n)})\Big],
  \label{eq:bon}
\end{equation}
where $\ell_d$ is evaluated on $\mathbf{X}^{(n)}$ and summed over the description tokens, and the two terms are added without weights.

\begin{table}[t]
  \centering
  \caption{Isolated sign recognition top-1 accuracy (\%). KP denotes 2D keypoints, K400 Kinetics-400~\cite{kinetics400}, K710 Kinetics-710~\cite{uniformerv2}, SpT Spreadthesign~\cite{spreadthesign}, YT-ASL YouTube-ASL~\cite{youtubeasl}, CSL-News the corpus of~\cite{unisign}, and Dict.\ dictionary descriptions~\cite{national_sign_dictionary,asllex,asllex2}. Best results are in bold and second best are underlined.}
  \label{tab:slr}
  \footnotesize
  \setlength{\tabcolsep}{1.6pt}
  \begin{tabular}{@{}lll cc cc@{}}
    \toprule
    & & & \multicolumn{2}{c}{NationalCSL-DP} & \multicolumn{2}{c}{ASL Citizen} \\
    \cmidrule(lr){4-5}\cmidrule(l){6-7}
    Method & Input & Auxiliary  & Val & Test & Val & Test \\
    \midrule
    SignCLIP~\cite{signclip} & KP & SpT & -- & -- & -- & 60 \\
    SHuBERT~\cite{shubert} & RGB+KP & YT-ASL & -- & -- & -- & 65 \\
    SignDeg~\cite{signdeg} & RGB+KP & YT-ASL & -- & -- & -- & 70.4 \\
    \midrule
    NLA-SLR~\cite{nlaslr} & RGB & K400 & 92.56 & 91.73 & 80.85 & 71.59 \\
    NLA-SLR~\cite{nlaslr} & KP & K400 & 92.98 & 93.40 & 86.04 & 78.43 \\
    NLA-SLR~\cite{nlaslr} & RGB+KP & K400 & 90.17 & 93.65 & 77.95 & 70.75 \\
    VSNet~\cite{vsnet} & KP & -- & 92.28 & 92.70 & 84.18 & 77.07 \\
    VSNet~\cite{vsnet} & SMPL-X & -- & 90.16 & 86.93 & 85.64 & 76.84 \\
    VideoMAEv2~\cite{videomaev2} & RGB & K710 & 92.71 & 94.37 & 85.09 & 78.82 \\
    Uni-Sign~\cite{unisign} & KP & CSL-News & 93.27 & 93.83 & 87.80 & 78.19 \\
    \midrule
    \rowcolor{oursrow}Ours, greedy & SiMPL-X & Dict. & \underline{94.83} & \underline{94.43} & \underline{88.06} & \underline{80.71} \\
    \rowcolor{oursrow}Ours & SiMPL-X & Dict. & \textbf{95.58} & \textbf{94.61} & \textbf{89.06} & \textbf{82.16} \\
    \bottomrule
  \end{tabular}
\end{table}

\begin{table}[t]
  \centering
  \caption{Sign generation by Rec@$k$ (\%) and FID. Real motion uses one test clip per sign, unlike \cref{tab:slr}, and training clips for FID.}
  \label{tab:slg}
  \small
  \setlength{\tabcolsep}{3pt}
  \begin{tabular}{@{}lcccccc@{}}
    \toprule
    & \multicolumn{3}{c}{NationalCSL-DP} & \multicolumn{3}{c}{ASL Citizen} \\
    \cmidrule(lr){2-4}\cmidrule(l){5-7}
    Method & R@1 & R@3 & FID$\downarrow$ & R@1 & R@3 & FID$\downarrow$ \\
    \midrule
    Real motion & 87.19 & 95.73 & 107.27 & 77.30 & 92.02 & 32.69 \\
    \midrule
    SOKE~\cite{soke} & 34.88 & 44.34 & 160.10 & 9.01 & 15.31 & 85.96 \\
    T2M-GPT~\cite{t2mgpt} & 61.11 & 75.64 & 142.05 & 15.38 & 28.60 & 86.51 \\
    MMM~\cite{mmm} & 84.79 & 93.73 & 125.32 & 49.76 & 70.60 & 60.62 \\
    MoMask++~\cite{snapmogen} & 86.61 & 94.56 & 126.96 & 45.51 & 64.41 & 89.45 \\
    \midrule
    \rowcolor{oursrow}Ours w/o verification & \underline{93.83} & \underline{98.29} & \underline{111.42} & \underline{61.52} & \underline{78.36} & \underline{59.69} \\
    \rowcolor{oursrow}Ours & \textbf{96.24} & \textbf{99.28} & \textbf{110.70} & \textbf{75.61} & \textbf{90.08} & \textbf{53.20} \\
    \bottomrule
  \end{tabular}
\end{table}

\section{Experiments}
\label{sec:exp}

\subsection{Setup}
\label{sec:setup}

\noindent\textbf{Datasets and implementation.}
We evaluate on two isolated sign language datasets. NationalCSL-DP~\cite{nationalcsl} comprises 6{,}707 Chinese signs, each performed by ten signers. Following the protocol established by the dataset authors~\cite{jing2026dualview}, we train on eight signers and reserve one for validation and one for testing. For American Sign Language, we use ASL Citizen~\cite{desai2023asl}, comprising 83{,}399 videos spanning 2{,}731 signs and 52 signers, with its official signer-independent splits. Across both datasets, we select checkpoints (for our model, one checkpoint for both directions, by validation recognition accuracy) and inference settings exclusively on the validation sets and report results on the held-out test sets. Generation verifies $N=10$ candidates per sign unless stated otherwise.
The backbone is Qwen3-0.6B-Base~\cite{qwen3} with LoRA~\cite{lora} of rank 64, trained jointly for 16k steps.

\noindent\textbf{Metrics.}
Recognition is evaluated by per-instance top-1 accuracy.
Generation is evaluated by back-translation~\cite{progtrans,soke}, namely whether a recognizer identifies the intended gloss from the generated motion.
As the scorer we retrain VSNet~\cite{vsnet}, a keypoint recognizer, on the real SMPL-X training motion of each dataset, and keep it fixed for all generators.
The scorer is independent of our model, whose verification uses only its own recognition direction.
The scorer classifies one generated clip per test sign, and we report Rec@$k$, written R@$k$ in the tables, the fraction of test signs whose gloss is ranked in the top $k$.
We also report FID against real test motion in the feature space of the scorer.

\subsection{Main results}
\label{sec:exp_sota}

\paragraph{Recognition.}
As existing unified sign language models~\cite{liu2026bridging,li2026signgpt,an2026signflip} have not released code, we compare SignEcho with task-specific methods in each direction, starting with isolated sign recognition in \Cref{tab:slr}.
We train NLA-SLR~\cite{nlaslr}, VSNet~\cite{vsnet}, VideoMAEv2~\cite{videomaev2}, and Uni-Sign~\cite{unisign} with their official recipes. For SignCLIP~\cite{signclip}, SHuBERT~\cite{shubert}, and SignDeg~\cite{signdeg}, we report their published ASL Citizen results from~\cite{signdeg}.

\noindent\textbf{\emph{Quantitative Results.}}
Using only SMPL-X motion and dictionary descriptions, without pretraining on additional video or sign language corpora, SignEcho achieves 94.61\% on NationalCSL-DP and 82.16\% on ASL Citizen.
It outperforms the strongest previous method on both datasets, VideoMAEv2 (94.37\% and 78.82\%), which is pretrained on Kinetics-710~\cite{uniformerv2}, as well as methods that use additional sign language data, such as Uni-Sign and SignDeg.
Even greedy decoding reaches 94.43\% and 80.71\%, showing that the strong recognition performance is already achieved before test-time views and verification.
The improvement is also not attributable to the SMPL-X input alone: replacing keypoints with SMPL-X lowers VSNet from 92.70\% to 86.93\% on NationalCSL-DP and from 77.07\% to 76.84\% on ASL Citizen, whereas SignEcho exceeds the SMPL-X version of VSNet by 7.68 and 5.32 points, respectively.

\begin{figure*}[t]
  \centering
  \includegraphics[width=\linewidth]{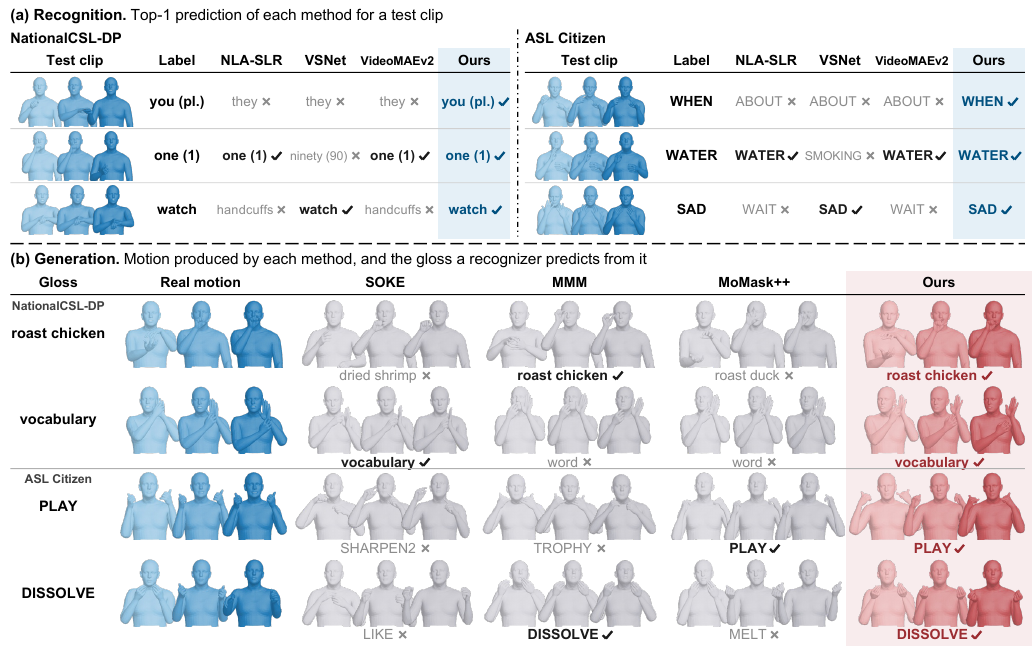}
  \caption{Test examples on NationalCSL-DP and ASL Citizen. (a) Recognition, with the input clip, its gloss, and each method's top-1 prediction. (b) Generation, with the real clip and each method's output, labeled with the gloss that the scorer of \cref{tab:slg} recognizes.}
  \label{fig:qual}
\end{figure*}

\noindent\textbf{\emph{Qualitative Results.}}
In \Cref{fig:qual}(a), SignEcho distinguishes signs that differ only in subtle details. For example, all three baselines recognize \textit{you (pl.)} as \textit{they}. According to the dictionary~\cite{national_sign_dictionary}, both point with the index finger and then turn a flat hand, but \textit{you (pl.)} points ``at the addressee'' while \textit{they} points ``sideways at a third person'' and turns ``at the side of the body'', which SignEcho captures.

\paragraph{Generation.}
We compare SignEcho with SOKE~\cite{soke}, which also generates SMPL-X sign motion, and with T2M-GPT~\cite{t2mgpt}, MMM~\cite{mmm}, and MoMask++~\cite{snapmogen}, following~\cite{soke} to adapt these open-source human motion generators to sign generation.
Since SOKE retrieves a sign instance corresponding to each input word from an external dictionary, it would directly provide an example of the target sign in the isolated setting, leading to a potentially unfair comparison. We therefore train SOKE without retrieval.
All baselines are trained on the same gloss-motion pairs, while all other settings follow their official configurations, with checkpoints selected by the lowest validation loss.

\noindent\textbf{\emph{Quantitative Results.}}
As shown in \Cref{tab:slg}, SignEcho achieves 96.24\% and 75.61\% Rec@1 on NationalCSL-DP and ASL Citizen, outperforming the strongest baselines by 9.63 and 25.85 points.
Even a single sample without verification already reaches 93.83\% and 61.52\%.
Real test motion (87.19\%) is recognized less often than our output on NationalCSL-DP, as the unseen test signer performs each sign in their own way, whereas a generator can produce a typical version, and text-to-motion generators likewise exceed real motion in retrieval precision on HumanML3D~\cite{humanml3d,momask,lamp}.
SignEcho also obtains the lowest FID on both datasets, while verification further improves both Rec@1 and FID.

\noindent\textbf{\emph{Qualitative Results.}}
As shown in \Cref{fig:qual}(b), SignEcho better preserves fine sign-specific details.
For example, it correctly generates the two raised Y-hands of PLAY, while competing methods sometimes preserve the coarse motion but lose discriminative handshape details, leading to confusions such as MELT versus DISSOLVE. According to ASL-LEX~\cite{asllex,asllex2}, both are two-handed signs made in front of the body, but DISSOLVE uses ``a flat O handshape'' with contact and a straight movement, whereas MELT uses ``an open B handshape'' without contact and an arc.

\subsection{Asymmetric unification}
\label{sec:exp_asym}
\label{sec:exp_unified}

\begin{table}[t]
  \centering
  \caption{The ablation study of asymmetric unification on ASL Citizen (\%). Recognition is evaluated using greedy top-1 accuracy, and generation using single-sample Rec@1.}
  \label{tab:asym}
  \small
  \setlength{\tabcolsep}{4pt}
  \begin{tabular}{@{}llcc@{}}
    \toprule
    \multicolumn{2}{c}{Representation} & \multicolumn{2}{c}{Accuracy} \\
    \cmidrule(r){1-2}\cmidrule(l){3-4}
     Recognition & Generation & Recognition & Generation \\
    \midrule
    Discrete & Discrete & 65.92 & \textbf{64.88} \\
    Continuous & Continuous & \textbf{80.78} & 40.35 \\
    Discrete & Continuous & 65.94 & 42.33 \\
    \rowcolor{oursrow}Continuous & Discrete (Ours) & \underline{80.71} & \underline{61.52} \\
    \bottomrule
  \end{tabular}
\end{table}

\noindent\textbf{Representations for recognition and generation.}
\Cref{tab:asym} compares different choices of motion representations for recognition and generation while keeping all other settings fixed, without self-verification. For continuous generation, we reimplement SignFLIP~\cite{an2026signflip} based on its published description, as official code is unavailable.
Replacing continuous features with discrete tokens reduces recognition accuracy from 80.71\% to 65.92\%, indicating a loss of discriminative information. Conversely, continuous generation reduces Rec@1 from 61.52\% to 40.35\%. The reversed asymmetric configuration also underperforms in both tasks (65.94\% and 42.33\%).
While discrete representations achieve the highest generation accuracy (64.88\%), they substantially compromise recognition.
Each symmetric design sacrifices one direction, whereas our asymmetric design is the only one that is strong in both.

\begin{table}[t]
  \centering
  \caption{SiMPL-X and encoder pretraining on ASL Citizen without verification (\%).}
  \label{tab:repr}
  \small
  \setlength{\tabcolsep}{4pt}
  \begin{tabular}{@{}lcc@{}}
    \toprule
    Configuration & Recognition & Generation \\
    \midrule
    \rowcolor{oursrow}Ours (full model) & \textbf{80.71} & \textbf{61.52} \\
    \midrule
    w/o SiMPL-X (using SMPL-X)  & 76.92 & 54.92 \\
    w/o encoder pretraining & 66.80 & 57.78 \\
    \bottomrule
  \end{tabular}
\end{table}

\noindent\textbf{SiMPL-X.}
\Cref{tab:repr} compares SiMPL-X with raw SMPL-X parameters
under identical settings.
SiMPL-X improves recognition accuracy by 3.79 points and
generation Rec@1 by 6.60 points.
In contrast to SMPL-X, SiMPL-X explicitly represents handshape, palm orientation, and hand trajectories, reducing the complexity of learning these properties from hierarchical joint rotations.

\noindent\textbf{Encoder pretraining.}
\Cref{tab:repr} further evaluates the contribution of
masked motion pretraining.
Without pretraining, recognition accuracy decreases from 80.71\% to 66.80\%, while generation Rec@1 drops from 61.52\% to 57.78\%, although generation does not use the encoder, suggesting that a well-initialized encoder eases joint optimization. By reconstructing masked poses and frame-wise motion differences, pretraining encourages the encoder to learn articulatory structure and temporal dynamics.

\begin{table}[t]
  \centering
  \caption{Joint vs.\ single-task training without verification (\%).}
  \label{tab:joint}
  \small
  \setlength{\tabcolsep}{5pt}
  \begin{tabular}{@{}lcccc@{}}
    \toprule
    & \multicolumn{2}{c}{NationalCSL-DP}
    & \multicolumn{2}{c}{ASL Citizen} \\
    \cmidrule(lr){2-3}\cmidrule(l){4-5}
    Training Strategy & Rec. & Gen. & Rec. & Gen. \\
    \midrule
    Single-task & 94.24 & 93.27 & 80.20 & \textbf{63.64} \\
    \rowcolor{oursrow}Joint (ours) & \textbf{94.43} & \textbf{93.83}
                 & \textbf{80.71} & 61.52 \\
    \bottomrule
  \end{tabular}
\end{table}

\noindent\textbf{Joint training.}
\Cref{tab:joint} compares joint training with independently
training recognition and generation under the same
per-task training data.
Joint training raises recognition on both datasets (by 0.19 and 0.51 points); generation rises by 0.56 points on NationalCSL-DP and falls by 2.12 on ASL Citizen.

\subsection{Self-verification}
\label{sec:exp_verify}

\begin{table}[t]
  \centering
  \caption{Self-verification on ASL Citizen (\%).}
  \label{tab:verify}
  \label{tab:bon}
  \label{tab:verify_rec}
  \small
  \setlength{\tabcolsep}{3pt}
  \begin{tabular}{@{}lcccccc@{}}
    \toprule
    & \multicolumn{3}{c}{Generation} & \multicolumn{3}{c}{Recognition} \\
    \cmidrule(lr){2-4}\cmidrule(l){5-7}
    & R@1 & R@2 & R@3 & Top-1 & Top-2 & Top-3 \\
    \midrule
    Before verification & 61.52 & 73.42 & 78.36 & 81.86 & 90.73 & 93.14 \\
    After verification & 75.61 & 86.16 & 90.08 & 82.16 & 91.91 & 94.34 \\
    \bottomrule
  \end{tabular}
\end{table}

\Cref{tab:verify} compares both directions before and after verification. Generated candidates are selected by \cref{eq:bon}, and recognition uses beam search over test-time views in both rows, to which verification adds the checks of \cref{sec:verify}.

\noindent\textbf{Verifying generation.}
Verifying generation with the model's own recognition direction raises Rec@1 from 61.52\% to 75.61\% on ASL Citizen (\cref{tab:verify}), correcting 512 errors while introducing 127. The description check alone selects as well as the gloss likelihood, 74.92\% against 74.26\%, and their sum in \cref{eq:bon} is best (appendix). Verifying more candidates still helps beyond $N=10$, reaching 96.52\% on NationalCSL-DP and 76.64\% on ASL Citizen at $N=16$ (appendix).

\noindent\textbf{Verifying recognition.}
Rescoring the beam candidates with the checks raises recognition top-1 from 81.86\% to 82.16\% on ASL Citizen (\cref{tab:verify}), correcting 327 errors while introducing 227.
The gain is smaller than in generation, since the beam is already ranked by the recognition likelihood, whereas sampled realizations are unranked before verification and differ widely.
The checks score how well each candidate gloss explains the observed motion, which complements the recognition likelihood, and since they only reorder the beam, they help most in placing the correct gloss among the top few candidates. Top-2 and top-3 accuracy therefore rise more, to 91.91\% and 94.34\%.

\section{Conclusion}
\label{sec:conclusion}

We presented SignEcho, a single language model that uses continuous motion features for recognition and discrete tokens for generation, so that each direction uses the representation suited to its task.
Holding both directions in one model further lets the model verify its own candidates in both tasks at inference, as recognition verifies candidate realizations of a generated sign and recognition candidates are rescored by how well they explain the observed motion, without additional models or training.
SignEcho achieves state-of-the-art recognition and generation on NationalCSL-DP and ASL Citizen, and verification brings its largest gains to generation.
It is limited to isolated signs, inherits the fitting errors of SMPL-X, especially in the hands, and uses dictionary descriptions, which most but not all sign languages provide.

{
    \small
    \bibliographystyle{plainnat}
    \bibliography{main}
}
\appendix
\twocolumn[{\centering{\Large\bfseries Appendix}\par\vspace{1.5em}}]

This appendix complements the main paper as follows. \Cref{sec:supp_artic} details SiMPL-X and its exact conversion to and from SMPL-X, and \cref{sec:supp_desc} the dictionary descriptions, their reconstruction, and its ablation. \Cref{sec:suppl_loss,sec:suppl_hparams} detail the tokenizer and the motion encoder and list the hyperparameters including the verification weights. \Cref{sec:supp_repr_nc} details the ablated variants and repeats the ablations of the main paper on NationalCSL-DP. \Cref{sec:supp_verify_terms,sec:supp_uncertain} separate the verification terms, compare selection with an oracle and analyze where the verification of recognition helps, \cref{sec:supp_seeds} reports results across seeds, and \cref{sec:supp_tok_recon} measures how much sign identity the tokenizers of the generators preserve.

\FloatBarrier
\section{SiMPL-X motion representation}
\label{sec:supp_artic}
SMPL-X~\cite{smplx} parameterizes each joint $j$ by a rotation $\mathbf{R}_j$ relative to its kinematic parent $\pi(j)$.
We start from the $133$ SMPL-X parameters that are relevant to signing, namely the ten upper-body joints from the neck to the wrists, the $15$ joints of each hand, the jaw, and ten facial expression coefficients.
The global orientation, the lower body, and the eyes are not used.
In this parent-relative form, the orientation of the palm is the product of every rotation along the arm, and the shape of a finger is spread over the rotations of its three phalanges.
Signs that differ only in handshape or palm orientation therefore differ in several parameters at once.
SiMPL-X recomposes these parameters into the handshape, the arm and head, the jaw, the expression, and the hand path, laid out in \cref{tab:artic} and described below.

\noindent\textbf{Composed rotations.}
For a root joint $\rho$, we compose each joint below it down to $\rho$,
\begin{equation}
  \mathbf{G}^{\rho}_j =
  \begin{cases}
    \mathbf{R}_j & \text{if } \pi(j) = \rho, \\
    \mathbf{G}^{\rho}_{\pi(j)} \mathbf{R}_j & \text{otherwise},
  \end{cases}
\end{equation}
so that $\mathbf{G}^{\rho}_j$ is the rotation of joint $j$ relative to joint $\rho$, independent of every joint above $\rho$.
The finger joints are composed to their own wrist, which states the handshape directly and independently of the arm.
The ten upper-body joints are composed to the upper spine (\texttt{spine3}), so that the rotation of each wrist relative to the torso, and hence the palm orientation, is a single rotation.
The upper spine is the parent of the only joints in this set whose parent lies outside it, so the composition is exact and needs no parameter beyond the $133$.
The jaw stays relative to the head and describes mouth opening, and the expression coefficients are kept unchanged.

\noindent\textbf{Hand path.}
Rotations do not state where the hand moves, which carries the location and movement of a sign.
We therefore add the position of each wrist $h$ in the frame of the upper spine,
\begin{equation}
  \mathbf{q}_h = \sum_{j \in \mathcal{A}(h)} \mathbf{G}^{\texttt{spine3}}_j \, \mathbf{o}_j,
\end{equation}
where $\mathcal{A}(h)$ is the chain of collar, shoulder, elbow, and wrist on the side of $h$, and $\mathbf{o}_j$ is the constant offset of joint $j$ from its parent in a template skeleton shared by all signers.
The positions thus depend only on the pose and not on the body shape of the signer.
We also add their frame-to-frame velocities $\mathbf{q}_{h,t} - \mathbf{q}_{h,t-1}$, set to zero at the first frame.

\noindent\textbf{Inverse.}
All rotations are expressed in the continuous 6D form of~\cite{zhou2019continuity}, giving the $268$-dimensional vector of \cref{tab:artic}.
The mapping uses only the SMPL-X parameters and the fixed bone offsets, without the body model, keypoints, or shape parameters.
It is also invertible.
The first $256$ dimensions determine the $133$ parameters, by mapping each 6D vector to a rotation matrix with Gram--Schmidt orthogonalization~\cite{zhou2019continuity} and undoing the composition through $\mathbf{R}_j = (\mathbf{G}^{\rho}_{\pi(j)})^{\top} \mathbf{G}^{\rho}_j$.
The hand path is derived from the rotations and is not needed for the inverse.
Because every 6D vector maps to a valid rotation, any generated vector converts back to SMPL-X parameters for rendering and scoring.
Each dimension is standardized with statistics of the training split, and the recognition encoder embeds the left hand, right hand, body, face (jaw and expression), and hand path with separate input projections, since these parts differ widely in dimensionality.

\begin{table}[!htb]
  \centering
  \caption{Layout of the $268$-dimensional SiMPL-X representation per frame. Rotations are in the continuous 6D form, and the Relative to column gives the joint relative to which each block is expressed. The first four blocks ($256$ dimensions) convert back exactly to the $133$ SMPL-X parameters, and the hand path is derived from them.}
  \label{tab:artic}
  \small
  \setlength{\tabcolsep}{3pt}
  \begin{tabular}{@{}llll@{}}
    \toprule
    Block & Content & Relative to & Dims \\
    \midrule
    Handshape & $2 \times 15$ hand joints, 6D & own wrist & $180$ \\
    Arm and head & $10$ upper-body joints, 6D & upper spine & $60$ \\
    Jaw & jaw rotation, 6D & head & $6$ \\
    Expression & SMPL-X coefficients & -- & $10$ \\
    Hand path & wrist positions and velocities & upper spine & $12$ \\
    \bottomrule
  \end{tabular}
\end{table}

\begin{figure*}[!t]
  \centering
  \includegraphics[width=\linewidth]{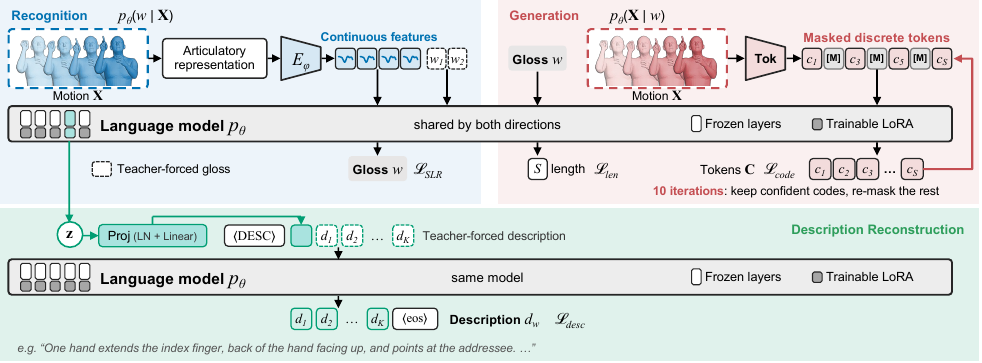}
  \caption{Description reconstruction. The hidden state $\mathbf{z}$ after the middle layers of the language model, taken at the position that predicts the first gloss token in recognition and at $\langle\texttt{MOT}\rangle$ in generation, is projected by $\mathrm{Proj}$ to one input embedding. After $\langle\texttt{DESC}\rangle$, the same language model decodes the dictionary description $d_w$ with teacher forcing and is trained with $\mathcal{L}_\text{desc}$ in \cref{eq:rec}. At inference, this pass runs only for the description check $\ell_d$ (\cref{eq:desc_check}).}
  \label{fig:desc_recon}
\end{figure*}

\section{Description reconstruction}
\label{sec:supp_desc}
\label{sec:descrec_supp}

Each gloss is paired with a description $d_w$ of its handshape, orientation, location, and movement, taken from the national dictionary for NationalCSL-DP~\cite{nationalcsl,national_sign_dictionary} and composed from the phonological coding of ASL-LEX for ASL Citizen~\cite{desai2023asl,asllex,asllex2}. \Cref{fig:desc_recon} illustrates the reconstruction.
For NationalCSL-DP, the description of each gloss is the entry of the national dictionary in its original Chinese. For each ASL Citizen sign, the ASL-LEX coding gives the hand configuration of a one- or two-handed sign, the selected fingers and their flexion, the thumb position, the handshape of the other hand, the location and the location it moves to, contact, the movement shape, repetition, and wrist twist, and fixed templates turn each field into an English sentence.
To make the prediction state informative about sign articulation, the model is trained to reconstruct this description.
Let $\mathbf{z}$ denote the hidden state after the middle layers, taken at the position that predicts the first gloss token in recognition and at the $\langle\texttt{MOT}\rangle$ position in generation.
A projection $\mathrm{Proj}$, consisting of layer normalization and a linear layer, maps $\mathbf{z}$ to a single input embedding, from which a separate pass of the same language model decodes the description,
\begin{equation}
  \mathcal{L}_\text{desc} = -\frac{1}{|d_w|}\sum_{i} \log p_\theta\big(d_{w,i} \mid d_{w,<i},\ \langle\texttt{DESC}\rangle\, \mathrm{Proj}(\mathbf{z})\big).
  \label{eq:rec}
\end{equation}
Without verification, the model emits only the gloss or the motion, so the reconstruction adds no inference cost, and the description pass runs only for the description check.

In verification, the description check scores the description of a candidate gloss $w$ from the state $\mathbf{z}_v$ computed from a motion $v$, either a test-time view of the clip in recognition or a candidate realization in generation,
\begin{equation}
  \ell_d(w, v) = \log p_\theta\big(d_w \mid \langle\texttt{DESC}\rangle\,\mathrm{Proj}(\mathbf{z}_v)\big),
  \label{eq:desc_check}
\end{equation}
summed over the description tokens or divided by their number $|d_w|$, and a gloss with several dictionary entries takes the description with the highest per-token score.

\Cref{tab:desc} removes the description reconstruction and keeps everything else.
Recognition changes by less than one point and generation by less than one point of Rec@1 on both datasets, and only the model with reconstruction can use the description in verification.
\Cref{tab:qual_desc,tab:qual_desc_asl} list the dictionary descriptions of every gloss shown in \cref{fig:qual}, both the targets and the wrong predictions of the compared methods. The NationalCSL-DP descriptions are translated from Chinese for this table.

\begin{table}[!htb]
  \centering
  \caption{Training with and without description reconstruction (\%), by recognition top-1 accuracy and generation Rec@$k$ on the test set. Both models share the tokenizer and the training recipe. Results are after verification, with $N=10$ candidates for generation. The model without reconstruction has no description check and is verified with the remaining terms. The two models differ by less than one point in every column.}
  \label{tab:desc}
  \small
  \setlength{\tabcolsep}{4pt}
  \resizebox{\linewidth}{!}{%
  \begin{tabular}{@{}llccccc@{}}
    \toprule
    & & \multicolumn{2}{c}{Recognition} & \multicolumn{3}{c}{Generation} \\
    \cmidrule(lr){3-4}\cmidrule(l){5-7}
    & & Val & Test & R@1 & R@2 & R@3 \\
    \midrule
    \rowcolor{oursrow}NationalCSL-DP & Ours & 95.58 & {94.61} & {96.24} & {98.85} & {99.28} \\
    & w/o description reconstruction & {95.76} & 94.21 & 96.13 & 98.74 & {99.28} \\
    \midrule
    \rowcolor{oursrow}ASL Citizen & Ours & 89.06 & {82.16} & 75.61 & 86.16 & {90.08} \\
    & w/o description reconstruction & {89.07} & 81.49 & {76.49} & {86.43} & 89.51 \\
    \bottomrule
  \end{tabular}}
\end{table}

\begin{table}[!t]
  \centering
  \caption{Hyperparameters of SignEcho. The verification settings in the last block, namely the weights $\gamma$, $\alpha$, and $\beta$ of \cref{eq:rerank}, the view sets, and the normalization of $\ell_d$, are selected on the validation set of each dataset and applied unchanged to the test set.}
  \label{tab:hparams}
  \small
  \setlength{\tabcolsep}{4pt}
  \resizebox{\linewidth}{!}{%
  \begin{tabular}{@{}llr@{}}
    \toprule
    Stage & Setting & Value \\
    \midrule
    Tokenizer & levels, codes (body, hand) & 3, 96, 256 \\
     & $\lambda_\text{vel}$, $\lambda_\text{cm}$, EMA decay & 0.5, 0.02, 0.99 \\
    \midrule
    Encoder & steps, batch size & 60k, 128 \\
    pretraining & learning rate, weight decay & $5{\times}10^{-4}$, 0.05 \\
     & masked fraction, span (tokens) & 70\%, 2--4 \\
     & mirroring, crop (kept frames) & 0.5, 0.5 ($\geq 80\%$) \\
    \midrule
    Language & backbone & Qwen3-0.6B-Base~\cite{qwen3}, frozen \\
    model & adaptation & LoRA~\cite{lora} on all projections, shared \\
     & middle layers repeated & 9--20 of 28, twice \\
    \midrule
    Joint & optimizer, steps & AdamW, 16k \\
    training & batch size & 512 \\
     & learning rate, weight decay & $2{\times}10^{-4}$, 0.01 \\
     & schedule, warmup & cosine, 3\% \\
     & gradient clipping & 1.0 \\
     & LoRA rank, $\alpha$, dropout & 64, 128, 0.05 \\
     & $\lambda_\text{len}$, $\lambda_\text{desc}$ & 0.5, 0.1 \\
     & gloss dropout for guidance & 0.1 \\
     & label smoothing & 0.1 \\
    \midrule
    Inference & masked decoding iterations & 10 \\
     & guidance scale, top-$k$, temperature & 2.5, 10, 1.0 \\
     & candidates $N$ & 10 \\
     & beam size & 10 \\
     & test-time views (all) & original, mirror, $1.25{\times}$ speed \\
     & generative check masks $K$ & 8 \\
    \midrule
    Verification & $\gamma$, $\alpha$, $\beta$, ASL Citizen & 0.3, 0.005, 0 \\
    (on validation) & $\gamma$, $\alpha$, $\beta$, NationalCSL-DP & 0.01, 0.03, 0.1 \\
     & beam views $\mathcal{V}$ & original, mirror \\
     & description views $\mathcal{V}_d$, ASL Citizen & original \\
     & description views $\mathcal{V}_d$, NationalCSL-DP & all three \\
     & normalization of $\ell_d$ & sum over tokens \\
    \bottomrule
  \end{tabular}}
\end{table}

\section{Tokenizer and motion encoder}
\label{sec:suppl_impl}
\label{sec:suppl_model}
\label{sec:suppl_loss}
The tokenizer and the motion encoder are trained before joint training. The tokenizer is then frozen, whereas the motion encoder is trained further with the language model.

\noindent\textbf{Tokenizer.}
The tokenizer of \cref{sec:slg} is trained on the training split with
\begin{equation}
  \mathcal{L}_\text{tok} = \mathrm{SL}_1(\hat{\mathbf{X}},\mathbf{X}) + \lambda_\text{vel}\,\mathcal{L}_\text{vel} + \lambda_\text{cm}\,\mathcal{L}_\text{cm},
  \label{eq:tok}
\end{equation}
where $\mathrm{SL}_1$ is the Smooth-L1 loss on the reconstructed frames, $\mathcal{L}_\text{vel}$ applies the same loss to frame differences, and $\mathcal{L}_\text{cm}$ is the commitment loss~\cite{vqvae}, with the codebook sizes and weights of \cref{tab:hparams}.

\noindent\textbf{Motion encoder.}
The motion encoder $f$ embeds the left hand, right hand, body, face, and hand path of SiMPL-X ($90$, $90$, $60$, $16$, and $12$ dimensions) by separate MLPs into $256$, $256$, $240$, $64$, and $64$ dimensions.
The concatenated $880$ dimensions are normalized by RMSNorm and fused to $768$.
$\mathrm{Down}_4$ consists of two 1D convolutions with kernel size four and stride two, each followed by GELU and RMSNorm.
The downsampled features receive sinusoidal position encodings and pass through a four-layer Transformer, and an MLP projects them into the embedding space of the language model.
In the masked pretraining of \cref{eq:mm}, each masked span covers two to four motion tokens, and the masked frames are replaced by a learned token at the input.

\FloatBarrier
\section{Hyperparameters}
\label{sec:suppl_hparams}
\Cref{tab:hparams} lists the hyperparameters, including the loss weights of \cref{eq:total} for joint training, whose batches mix both directions equally. The verification weights $\gamma$, $\alpha$, and $\beta$ of \cref{eq:rerank}, the view sets, and the normalization of $\ell_d$ are selected on the validation set of each dataset and then applied unchanged to the test set, and the table reports the selected values.

\noindent\textbf{Data augmentation.}
Augmentation is applied only to the recognition examples of the training split, and the generation examples, which read the precomputed tokenizer codes, are not augmented.
Every training clip is added once more as its mirror image, reflected through the sagittal plane with the left and right parts swapped. On NationalCSL-DP the words for left and right in its description are swapped as well, whereas the descriptions of ASL Citizen refer to the dominant and the other hand and remain valid.
On NationalCSL-DP, each epoch further adds twice as many stitched sequences as there are training clips.
Each stitched sequence joins 2 to 8 randomly drawn clips, trims the rest pose at every inner join by a random threshold on the wrist distance from the rest pose, and blends consecutive clips over 3 to 6 frames, and its target lists the glosses of the joined signs in order.
On ASL Citizen, every training clip is instead resampled in time by a ratio drawn uniformly from $[0.7, 1.6]$.
Encoder pretraining uses only the unlabeled training split of each dataset and applies mirroring and random crops (each with probability $0.5$, keeping at least $80\%$ of the frames), temporal resampling by a ratio in $[0.7, 1.6]$, and on NationalCSL-DP stitching with probability $0.5$.

\FloatBarrier
\section{Ablations on NationalCSL-DP}
\label{sec:supp_repr_nc}

\Cref{tab:asym_nc,tab:repr_nc} repeat the ablations of \cref{tab:asym,tab:repr} on NationalCSL-DP.
In \cref{tab:asym,tab:asym_nc}, every variant pretrains its recognition encoder by masked modeling on its own input, and discrete recognition takes the summed codebook vectors of the frozen tokenizer as input to an encoder of our size, pretrained by masking whole tokens.
For continuous generation, we follow Stage 3 of SignFLIP~\cite{an2026signflip} within our model. The length head predicts the number of encoder steps, each step becomes a learnable query that attends to the gloss inside the language model, and a linear layer maps its hidden state to the feature space of a frozen copy of our pretrained motion encoder. The frozen pretraining head $g$ decodes these features to SiMPL-X frames. The generation loss is the SignFLIP objective, a Smooth-L1 reconstruction of the frames, a distillation term ($1-\cos$ plus the squared error) between the predicted features and the encoder features of the real motion with weight $1.0$, and a Smooth-L1 term on the hand channels with weight $0.5$. The reversed variant uses the same generation with the discrete reader.

\begin{table}[!htb]
  \centering
  \caption{Ablation of asymmetric unification on NationalCSL-DP (\%), the counterpart of \cref{tab:asym}. Each row is one model trained with the stated motion representation for each direction, evaluated on the test set without verification. Recognition is evaluated using greedy top-1 accuracy, and generation using single-sample Rec@1. Continuous generation loses more than 20 points of Rec@1 relative to our model, and only the asymmetric design is best in both directions. Best results are in bold and second best are underlined.}
  \label{tab:asym_nc}
  \small
  \setlength{\tabcolsep}{4pt}
  \begin{tabular}{@{}llcc@{}}
    \toprule
    \multicolumn{2}{c}{Representation} & \multicolumn{2}{c}{Accuracy} \\
    \cmidrule(r){1-2}\cmidrule(l){3-4}
     Recognition & Generation & Recognition & Generation \\
    \midrule
    Discrete & Discrete & 93.26 & \underline{92.64} \\
    Continuous & Continuous & \underline{94.32} & 71.69 \\
    Discrete & Continuous & 93.50 & 73.45 \\
    \rowcolor{oursrow}Continuous & Discrete (Ours) & \textbf{94.43} & \textbf{93.83} \\
    \bottomrule
  \end{tabular}
\end{table}

As on ASL Citizen (\cref{tab:asym}), each symmetric design sacrifices one direction (\cref{tab:asym_nc}). Reading discrete tokens lowers recognition to 93.26\%, and generating continuous motion lowers Rec@1 to 71.69\%, whereas our asymmetric design is best in both directions on NationalCSL-DP. SiMPL-X also improves both directions over raw SMPL-X parameters (\cref{tab:repr_nc}).
Training the encoder from scratch lowers recognition from 94.43\% to 93.61\% and generation from 93.83\% to 92.08\%, a smaller drop than on ASL Citizen (\cref{tab:repr}).

\begin{table}[!htb]
  \centering
  \caption{SiMPL-X and encoder pretraining on NationalCSL-DP without verification (\%), the counterpart of \cref{tab:repr}. Recognition is greedy top-1 accuracy and generation is single-sample Rec@1 on the test set. Each row below the full model changes one component, and both changes lower both directions.}
  \label{tab:repr_nc}
  \small
  \setlength{\tabcolsep}{4pt}
  \begin{tabular}{@{}lcc@{}}
    \toprule
    Configuration & Recognition & Generation \\
    \midrule
    \rowcolor{oursrow}Ours (full model) & \textbf{94.43} & \textbf{93.83} \\
    \midrule
    w/o SiMPL-X (using SMPL-X)  & 93.15 & 93.11 \\
    w/o encoder pretraining & 93.61 & 92.08 \\
    \bottomrule
  \end{tabular}
\end{table}

\FloatBarrier

\FloatBarrier
\section{Verification terms}
\label{sec:supp_verify_terms}

\begin{figure}[!htb]
  \centering
  \includegraphics[width=\linewidth]{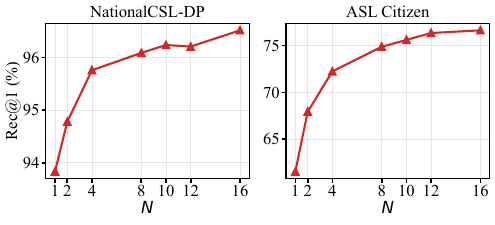}
  \caption{Generation Rec@1 (\%) against the number $N$ of verified candidates. For each test gloss, $N$ motions are sampled and the one with the highest gloss and description likelihood under the recognition direction is kept (\cref{eq:bon}). $N=1$ is a single sample without verification, and $N=10$ is the setting of the main paper. Rec@1 is still higher at $N=16$ (96.52\% on NationalCSL-DP and 76.64\% on ASL Citizen) than at $N=10$ (96.24\% and 75.61\%).}
  \label{fig:verify_n}
\end{figure}

\Cref{tab:verify_terms} separates the verification terms.
In generation, the gloss and description likelihoods are each effective on their own and their sum is best, and in recognition each check improves validation accuracy on top of test-time views and both together are best on test.
Selection closes about half of the gap between a single sample and the oracle that knows which candidate is correct, from 93.83\% to 96.24\% of 99.05\% on NationalCSL-DP and from 61.52\% to 75.61\% of 90.66\% on ASL Citizen. Averaged over the ten candidates, a single sample reaches 93.77\% and 62.34\%, close to the unverified sample of \cref{tab:slg}.
\Cref{fig:verify_n} shows that verifying more candidates still helps beyond $N=10$.

\begin{table}[!htb]
  \centering
  \caption{Verification terms on both datasets (\%). Top: Generation (test Rec@$k$) scores $N=10$ candidate realizations by the likelihood of the gloss, of its description, or of both (\cref{eq:bon}). Bottom: Recognition (top-1) adds the description check and the generative check to beam search with test-time views (\cref{eq:rerank}). All choices are made on validation. The rows ``Both'' and ``+ both checks'' are the results of the main paper. The oracle counts a sign as correct when any of the $N=10$ candidates is correct.}
  \label{tab:verify_terms}
  \small
  \setlength{\tabcolsep}{3pt}
  \resizebox{\linewidth}{!}{%
  \begin{tabular}{@{}lcccccc@{}}
    \toprule
    & \multicolumn{3}{c}{NationalCSL-DP} & \multicolumn{3}{c}{ASL Citizen} \\
    \cmidrule(lr){2-4}\cmidrule(l){5-7}
    Generation, $N=10$ & R@1 & R@2 & R@3 & R@1 & R@2 & R@3 \\
    \midrule
    Unverified (one sample) & 93.83 & 97.09 & 98.29 & 61.52 & 73.42 & 78.36 \\
    Random candidate (mean over 10) & 93.77 & 97.38 & 98.36 & 62.34 & 74.00 & 78.95 \\
    Gloss likelihood & 95.98 & 98.64 & 99.22 & 74.26 & 85.46 & 89.16 \\
    Description likelihood & 95.82 & 98.52 & 99.16 & 74.92 & 84.66 & 88.54 \\
    Both & 96.24 & 98.85 & 99.28 & 75.61 & 86.16 & 90.08 \\
    Oracle (any candidate) & 99.05 & 99.83 & 99.94 & 90.66 & 95.28 & 96.63 \\
    \midrule
    Recognition & Val & Test & & Val & Test & \\
    \midrule
    Beam search & 94.91 & 94.41 & & 88.45 & 81.02 & \\
    Beam search with test-time views & 95.39 & 94.50 & & 88.79 & 81.86 & \\
    + description check & 95.46 & 94.49 & & 89.04 & 82.14 & \\
    + generative check & 95.54 & 94.58 & & 88.86 & 81.90 & \\
    + both checks & 95.58 & 94.61 & & 89.06 & 82.16 & \\
    \bottomrule
  \end{tabular}}
\end{table}

\FloatBarrier
\section{Analysis of recognition verification}
\label{sec:supp_uncertain}

\Cref{tab:uncertain} restricts the test set to the clips on which the model is uncertain, whose first and second candidates differ in score by less than $0.5$.
On these clips the generative check alone raises top-1 by 5.1 points on NationalCSL-DP and 1.3 points on ASL Citizen, and both checks together by 6.3 and 3.9 points, whereas ASL Citizen clips with a margin of at least $2$ are almost unchanged (86.34\% to 86.37\%).
Verification thus acts where the model hesitates and leaves confident predictions intact.
NationalCSL-DP has only 79 such clips, so we report this grouping as an analysis.

\begin{table}[!htb]
  \centering
  \caption{Recognition verification on uncertain test clips (top-1, \%), namely the clips whose first and second candidates after beam search with test-time views differ in score by less than $0.5$. ``Clips'' is the number of such clips, ``Beam + views'' is beam search with test-time views before verification, and the other columns add the checks to it. Both checks together raise top-1 on these clips by 6.3 and 3.9 points.}
  \label{tab:uncertain}
  \small
  \setlength{\tabcolsep}{3pt}
  \resizebox{\linewidth}{!}{%
  \begin{tabular}{@{}lcccc@{}}
    \toprule
    & Clips & Beam + views & + generative check & + both checks \\
    \midrule
    NationalCSL-DP & 79 & 48.10 & 53.16 & 54.43 \\
    ASL Citizen & 845 & 33.61 & 34.91 & 37.51 \\
    \bottomrule
  \end{tabular}}
\end{table}

\FloatBarrier
\section{Results across seeds}
\label{sec:supp_seeds}
\Cref{tab:seeds} reports three seeds of our NationalCSL-DP model with the configuration of the main paper, the first being the model of the main paper. For each seed, the checkpoint and the verification weights are selected on the validation set. Greedy recognition varies by $0.34$ points and single-sample Rec@1 by $0.42$ points across seeds ($0.26$ and $0.74$ with full inference), and full inference improves recognition over greedy decoding by $0.18$ to $0.26$ points, and verification improves generation Rec@1 by $2.23$ to $2.57$ points on every seed.

\begin{table}[!htb]
  \centering
  \caption{Recognition top-1 (\%) and generation Rec@1 (\%) on the NationalCSL-DP test set for three seeds, without and with verification. Generation without verification uses one sample, and generation with verification selects the best of ten samples. Recognition compares greedy decoding with full inference, namely beam search with test-time views plus both checks. The checkpoint and the verification weights are selected on validation for each seed, and full inference improves both directions over a single pass on every seed.}
  \label{tab:seeds}
  \small
  \setlength{\tabcolsep}{3pt}
  \resizebox{\linewidth}{!}{%
  \begin{tabular}{@{}lcccc@{}}
    \toprule
    & \multicolumn{2}{c}{Recognition} & \multicolumn{2}{c}{Generation} \\
    \cmidrule(lr){2-3}\cmidrule(l){4-5}
    Seed & Greedy & Full & One sample & Verified \\
    \midrule
    1 (main paper) & 94.43 & 94.61 & 93.83 & 96.24 \\
    2 & 94.21 & 94.44 & 93.81 & 96.38 \\
    3 & 94.09 & 94.35 & 93.41 & 95.64 \\
    \midrule
    Mean $\pm$ std & 94.24 $\pm$ 0.17 & 94.47 $\pm$ 0.13 & 93.68 $\pm$ 0.24 & 96.09 $\pm$ 0.39 \\
    \bottomrule
  \end{tabular}}
\end{table}

\FloatBarrier
\section{Tokenizer reconstruction of the generators}
\label{sec:supp_tok_recon}

\Cref{tab:tok_recon} measures how much sign identity each generator's tokenizer preserves.
Our tokenizer is nearly lossless on NationalCSL-DP (86.38\% against 87.19\% for the real motion) and loses more on ASL Citizen.
SOKE separates the body and the two hands but quantizes each with a single codebook, while MoMask++ uses six residual levels but one codebook for the whole body. Both lose much of the sign identity on ASL Citizen (36.98\% and 43.46\%). Our tokenizer separates the left hand, the right hand, and the body and quantizes each with residual levels, and keeps 62.76\%. 

\begin{table}[!htb]
  \centering
  \caption{Tokenizer reconstruction of the generators in \cref{tab:slg} (test, \%). The real test motion is encoded and decoded by each generator's tokenizer and scored by the scorer of \cref{tab:slg}, one clip per sign. A higher Rec@$k$ means that the tokenizer preserves more of the sign identity. The last row is the real motion without a tokenizer, as in \cref{tab:slg}. VQ denotes a single quantization level and RVQ residual levels.}
  \label{tab:tok_recon}
  \small
  \setlength{\tabcolsep}{3pt}
  \begin{tabular}{@{}llcccc@{}}
    \toprule
    & & \multicolumn{2}{c}{NationalCSL-DP} & \multicolumn{2}{c}{ASL Citizen} \\
    \cmidrule(lr){3-4}\cmidrule(l){5-6}
    Method & Tokenizer & R@1 & R@3 & R@1 & R@3 \\
    \midrule
    SOKE~\cite{soke} & VQ & 61.77 & 78.18 & 36.98 & 54.82 \\
    T2M-GPT~\cite{t2mgpt} & VQ & 60.71 & 75.70 & 19.96 & 35.85 \\
    MMM~\cite{mmm} & VQ & 78.15 & 89.74 & 35.30 & 55.14 \\
    MoMask++~\cite{snapmogen} & RVQ & 79.02 & 89.93 & 43.46 & 61.74 \\
    \midrule
    Ours & RVQ & 86.38 & 95.07 & 62.76 & 81.55 \\
    \midrule
    Real motion & -- & 87.19 & 95.73 & 77.30 & 92.02 \\
    \bottomrule
  \end{tabular}
\end{table}

\FloatBarrier
\onecolumn
\begin{table}[!h]
  \centering
  \caption{Dictionary descriptions of the NationalCSL-DP glosses in \cref{fig:qual}, grouped by example. The first gloss of each group is the target, and the others are the wrong glosses that the compared methods predict (recognition) or that the scorer recognizes in their outputs (generation). The descriptions are translated from the Chinese entries of the national dictionary~\cite{national_sign_dictionary}, which the model reconstructs in the original, and (1) and (2) are the successive parts of a sign.}
  \label{tab:qual_desc}
  \small
  \renewcommand{\arraystretch}{1.1}
  \begin{tabular}{@{}lp{0.80\linewidth}@{}}
    \toprule
    Gloss & Description \\
    \midrule
    \multicolumn{2}{@{}l}{\textit{NationalCSL-DP, recognition}} \\
    you (pl.) & (1) One hand extends the index finger with the back of the hand facing up (or one hand stretches flat with the palm facing up) and points at the addressee. (2) One hand is held horizontally with the palm facing down and turns clockwise half a circle in a horizontal plane, while the eyes look at the addressee. \\
    they & (1) One hand extends the index finger (or one hand is held obliquely with the palm facing up) and points sideways at a third person. (2) One hand with the five fingers together and the palm facing down turns clockwise half a circle in a horizontal plane at the side of the body. \\
    one (1) & The index finger of one hand points up with the palm facing out (or in), or the index finger is held horizontally with the back of the hand facing out. \\
    ninety (90) & The index finger of one hand is bent with the back of its middle phalanx facing up and the thumb--index web facing in, and bends twice. \\
    watch & The left hand is held horizontally with the palm facing down. The thumb and index finger of the right hand pinch into a circle with the thumb--index web facing up and are placed at the left wrist. \\
    handcuffs & The left hand is held horizontally in a fist with the back of the hand facing up. The bent index finger of the right hand clasps the left wrist, as if wearing handcuffs. \\
    \midrule
    \multicolumn{2}{@{}l}{\textit{NationalCSL-DP, generation}} \\
    roast chicken & (1) Both hands bend all five fingers with the fingertips facing each other vertically. The left hand above stays still, and the right hand below it moves slightly up and down several times, indicating roasting over a fire. (2) The back of one hand is placed against the mouth, and the thumb and index finger first open and then pinch together, imitating a chicken's beak. \\
    dried shrimp & (1) The left hand is held horizontally. The right index finger first taps the left palm once and then jumps upward while bending. (2) The thumb and index finger of one hand are slightly open with the thumb--index web facing in. \\
    roast duck & (1) As in roast chicken. (2) The back of one hand is placed against the mouth, and the thumb, index, and middle fingers first open and then pinch together, imitating a duck's bill. \\
    vocabulary & The left hand is upright with the palm facing out. The index and middle fingers of the right hand are bent with the fingertips pointing in and move down the left palm while tapping it. \\
    word & The left hand is upright with the palm facing out. The index and middle fingers of the right hand are bent with the fingertips pointing in and tap the left palm once. \\
    \bottomrule
  \end{tabular}
\end{table}

\begin{table}[!t]
  \centering
  \caption{Dictionary descriptions of the ASL Citizen glosses in \cref{fig:qual}, composed from ASL-LEX, grouped by example. The first gloss of each group is the target, and the others are the wrong glosses that the compared methods predict (recognition) or that the scorer recognizes in their outputs (generation). Fixed templates turn each field of the ASL-LEX phonological coding~\cite{asllex,asllex2} into one sentence, and this text is what the model reconstructs. The two variants of ABOUT are separate glosses in ASL Citizen, and variant 1 has the same coding as WHEN, hence the same description.}
  \label{tab:qual_desc_asl}
  \small
  \renewcommand{\arraystretch}{1.1}
  \begin{tabular}{@{}lp{0.80\linewidth}@{}}
    \toprule
    Gloss & Description \\
    \midrule

    \multicolumn{2}{@{}l}{\textit{ASL Citizen, recognition}} \\
    WHEN & This is a two-handed sign with the same handshape on both hands, in which only the dominant hand moves. The dominant hand forms a 1 handshape, with the index finger selected and fully open. The thumb is closed. The other hand forms a 1 handshape. The sign is made at the hand (hand away) and moves to finger tip, with contact. The movement is circular. The wrist twists. \\
    ABOUT (variant 1) & This is a two-handed sign with the same handshape on both hands, in which only the dominant hand moves. The dominant hand forms a 1 handshape, with the index finger selected and fully open. The thumb is closed. The other hand forms a 1 handshape. The sign is made at the hand (hand away) and moves to finger tip, with contact. The movement is circular. The wrist twists. \\
    ABOUT (variant 2) & This is a two-handed sign with different handshapes, in which only the dominant hand moves. The dominant hand forms a 1 handshape, with the index finger selected and fully open. The thumb is closed. The other hand forms an O handshape. The sign is made at the hand (hand away) and moves to finger tip, with contact. The movement is circular. The wrist twists. \\
    WATER & This is a one-handed sign. The dominant hand forms a W handshape, with the pinky finger selected and curved. The thumb is open and touches the fingers. The sign is made at the head (chin), with contact. The movement is straight and repeated. \\
    SMOKING & This is a one-handed sign. The dominant hand forms a V handshape, with the index and middle fingers selected and fully open, spread apart. The thumb is closed. The sign is made at the head (mouth) and moves to head away, with contact. The movement is back and forth. The wrist twists. \\
    SAD & This is a two-handed sign in which both hands move, symmetrically or alternately. The dominant hand forms a 5 handshape, with all four fingers selected and fully open, spread apart. The thumb is open. The other hand forms a 5 handshape. The sign is made at the head (head away), without contact. The movement is straight. \\
    WAIT & This is a two-handed sign in which both hands move, symmetrically or alternately. The dominant hand forms a 5 handshape, with all four fingers selected and fully open, spread apart. The thumb is open. The finger flexion changes during the sign. The other hand forms a 5 handshape. The sign is made in the neutral space in front of the body, without contact. There is no path movement, and the sign is repeated. \\
    \midrule
    \multicolumn{2}{@{}l}{\textit{ASL Citizen, generation}} \\
    PLAY & This is a two-handed sign in which both hands move, symmetrically or alternately. The dominant hand forms a Y handshape, with the pinky finger selected and fully open. The thumb is open. The other hand forms a Y handshape. The sign is made in the neutral space in front of the body, without contact. There is no path movement, and the sign is repeated. The wrist twists. \\
    SHARPEN2 & This is a two-handed sign in which both hands move, symmetrically or alternately. The dominant hand forms a flat 1 handshape, with the index finger selected and flat. The thumb is closed. The other hand forms a flat 1 handshape. The sign is made in the neutral space in front of the body, with contact. The movement is an arc and repeated. The wrist twists. \\
    TROPHY & This is a two-handed sign in which both hands move, symmetrically or alternately. The dominant hand forms a Y handshape, with the pinky finger selected and fully open. The thumb is open. The other hand forms a Y handshape. The sign is made in the neutral space in front of the body, with contact. The movement is straight and repeated. \\
    DISSOLVE & This is a two-handed sign in which both hands move, symmetrically or alternately. The dominant hand forms a flat O handshape, with all four fingers selected and flat, held together. The thumb is open and touches the fingers. The finger flexion changes during the sign. The other hand forms a flat O handshape. The sign is made in the neutral space in front of the body, with contact. The movement is straight. \\
    LIKE & This is a one-handed sign. The dominant hand forms an 8 handshape, with the middle finger selected and flat. The thumb is open and touches the fingers. The finger flexion changes during the sign. The sign is made at the body (torso top) and moves to body away, with contact. The movement is straight. \\
    MELT & This is a two-handed sign in which both hands move, symmetrically or alternately. The dominant hand forms an open B handshape, with all four fingers selected and fully open, held together. The thumb is open and touches the fingers. The finger flexion changes during the sign. The other hand forms an open B handshape. The sign is made in the neutral space in front of the body, without contact. The movement is an arc. \\
    \bottomrule
  \end{tabular}
\end{table}
\clearpage
\twocolumn

\end{document}